\pdfoutput=1
\documentclass[10pt,a4paper]{article}
\usepackage[margin=2.35cm,top=2.25cm,bottom=2.45cm,footskip=30pt]{geometry}
\usepackage[T1]{fontenc}
\usepackage[utf8]{inputenc}
\usepackage{amsmath}
\usepackage{libertine}
\usepackage[libertine]{newtxmath}
\DeclareSymbolFont{etaletters}{OML}{lmm}{m}{it}
\DeclareMathSymbol{\standaloneeta}{\mathord}{etaletters}{"11}
\usepackage[scaled=0.87]{inconsolata}
\usepackage{microtype}
\usepackage[table]{xcolor}
\usepackage{booktabs,multirow,array,tabularx,graphicx}
\usepackage{float,caption,ragged2e}
\usepackage[numbers,sort&compress]{natbib}
\usepackage[hidelinks]{hyperref}
\usepackage{flafter,etoolbox}
\definecolor{tblHead}{gray}{1}
\newcommand{\papertitle}{Beyond Scaling}
\newcommand{\papersubtitle}{How Architecture, Training Dynamics, and Readout Shape EEG Foundation Models}
\newcommand{\papername}{\papertitle: \papersubtitle}
\hypersetup{pdftitle={\papername},pdfauthor={Jeet Bandhu Lahiri, Durga Sankari S, Sandeep Singh and Siddharth Panwar}}
\newcommand{\paperheading}[1][]{%
\begin{center}
{\fontsize{18}{23.5}\selectfont\bfseries Beyond Scaling: How Architecture, Training Dynamics,\\and Readout Shape EEG Foundation Models\par}
\vspace{13pt}
{\large Jeet Bandhu Lahiri\textsuperscript{1}\quad Durga Sankari S\textsuperscript{2}\quad Sandeep Singh\textsuperscript{2}\quad Siddharth Panwar\textsuperscript{2}\par}
\vspace{7pt}
{\small\textsuperscript{1}School of Computing and Electrical Engineering, Indian Institute of Technology Mandi, India\\
\textsuperscript{2}Mannas AI, India\par}
\vspace{3pt}
{\footnotesize\href{mailto:d23146@students.iitmandi.ac.in}{d23146@students.iitmandi.ac.in}\quad
\href{mailto:durga@mannas.ai}{durga@mannas.ai}\quad
\href{mailto:sandeep@mannas.ai}{sandeep@mannas.ai}\quad
\href{mailto:siddharth@mannas.ai}{siddharth@mannas.ai}\par}

#1
\end{center}}
\newcommand{\etadev}{\eta_{\mathrm{dev}}}
\newcommand{\etatest}{\eta_{\mathrm{test}}}

\newcommand{\resulttable}[3][\footnotesize]{%
  \begin{table}[htbp]\centering\caption{#3}\label{tab:#2}%
  {#1\setlength{\tabcolsep}{1.9pt}\renewcommand{\arraystretch}{1.13}\input{tables/#2.tex}\par}%
  \end{table}}

\newcommand{\plotresult}[3][htbp]{%
  \begin{figure}[#1]\centering\includegraphics[width=\linewidth]{figures/#2.pdf}%
  \caption{#3}\label{fig:#2}\end{figure}}

\begin{document}
\paperheading
\begin{abstract}
\noindent
Foundation models for electroencephalography (EEG) are growing quickly, yet it is still unclear which parts of their design make them useful. One model is expected to recognize sleep, detect seizures and decode movement, and these tasks depend on different properties of the signal: the state of the brain, the timing of brief events and location on the scalp. We followed these three kinds of information from the recording to the final decision, changing one design choice at a time across prediction targets, architectures, scale, optimizers, training schedules and readouts. The choices proved to be closely linked. The target decides what an encoder learns, scale helps once training is long enough to use it, and the readout decides how much of what was learned reaches the classifier. These findings led to Chiku, a family of compact encoders. We compared Chiku with three frontier EEG foundation models, AXON, PRATIBHA-2 and the released version of Meta's Universal Brain Model. With about a quarter of their parameters, and with every encoder read out in the same way, Chiku scored higher than all three on abnormality, sleep staging and seizure detection in the larger of two cohorts. From the original recordings alone it led on all five clinical and sleep tasks, while the larger models kept an advantage for movement and evoked responses. Distilled versions preserved most of Chiku's overall performance, and one with about 120 thousand parameters encodes ten seconds of EEG in about 3\,ms. The same principles also guided a new encoder with separate paths for state, event and location, which gave the best P300 detection in our comparison. A small model can thus achieve a great deal when every stage of its design protects the information it will need, and the resulting rules offer a practical path to the next generation of EEG foundation models.
\end{abstract}

{\small\noindent\textbf{Keywords}\quad EEG foundation models, efficient encoders, self-supervised learning, scaling, training dynamics, representation readout, knowledge distillation, brain--computer interfaces.\par}

\section{Introduction}
A clinician reading an EEG looks for three things. The first is the \emph{state} of the brain, such as the drift from wakefulness into sleep, which reshapes the rhythm of the signal over seconds and minutes. The second is the \emph{event}, such as an epileptic discharge that is over in a fraction of a second. The third is \emph{location}, since the same discharge over the left or the right hemisphere can point to a different diagnosis.

A foundation model for EEG ought to serve all three. It is trained without labels, usually by hiding part of a recording and predicting it from the rest~\citep{kostas2021bendr,yang2023biot,jiang2024labram,wang2024eegpt,wang2025cbramod,elouahidi2025reve}, and it is then applied to tasks it has never seen. Nothing in the pretraining exercise says which of the three to keep. A model rewarded for predicting band power can master a rhythm and never register when a discharge began. A model that represents the two hemispheres separately will still fail a left-versus-right task if its output is averaged over the scalp before a classifier sees it. In both cases the training loss looks healthy.

The usual response to a disappointing model is to make it larger. Scale does help~\citep{chen2026mind,han2025diver1}, and encoders for EEG have grown to a hundred million parameters and beyond. Yet advice that works for language, to train a larger model on more data until the loss stops falling~\citep{hoffmann2022chinchilla}, transfers imperfectly. Benchmarks report that the best model changes with the task and with the way it is adapted~\citep{xiong2026eegfmbench,wu2025adabrain,kastrati2025eegbench,banville2026neuralbench}, that classical decoders remain competitive~\citep{yang2026worth}, and that the checkpoint with the lowest pretraining loss need not transfer best~\citep{pan2026labramscale}. These findings are difficult to act on, because published models differ in data, target, architecture, size and evaluation all at once, and their scores cannot say which choice was responsible.

This article takes the question apart. We vary the design of one encoder step by step, find out what each choice preserves and what it costs, and build a model from the answers. That model, Chiku, is small. Its largest version has 23.7 million parameters, about a quarter of the size of the strongest published encoders, and it exceeds them on several clinical tasks. The study explains where this ability comes from, where it ends, and what a successor should do differently.

\subsection{Where information can be lost}
\begin{figure}[htbp]\centering
\includegraphics[width=\linewidth]{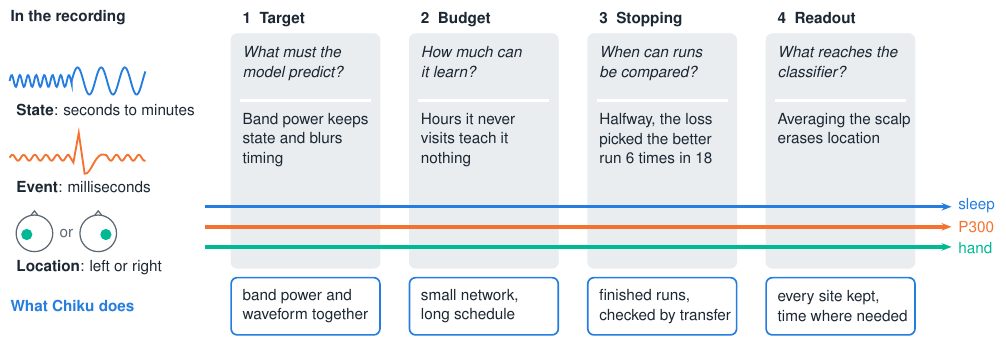}
\caption{\textbf{From the recording to the decision.} State, event and location must each pass four stages of design to be useful downstream. Each panel gives the question asked at that stage, one result from this study, and the choice that Chiku makes.}\label{fig:path}
\end{figure}

Our starting hypothesis is that the usefulness of an EEG foundation model depends on what survives a sequence of four stages (Fig.~\ref{fig:path}). The \textbf{target} determines what the encoder is rewarded for representing. The \textbf{budget} of size, data and training determines how much of that it has the opportunity to learn. The \textbf{stopping point} determines whether candidate models are compared at a moment when their ranking can be trusted. The \textbf{readout} determines how much of the representation reaches the classifier. Architecture is settled together with the target, and the budget and the stopping point together govern the dynamics of training. Information lost at one stage cannot be restored at the next, and a loss at any of them looks the same from outside: a poor score.

The hypothesis makes testable predictions. Changing the target should move tasks in opposite directions depending on whether they need state or timing. Extra data should be of no use to a run too short to visit it. The ranking of two unfinished runs should be able to reverse by the time they are complete. And with the weights held fixed, changing the readout alone should be able to change which design appears better. We tested each of these with controlled experiments, and all four held.

\subsection{From the study to Chiku and beyond}
The article follows the same path as the information. Sections~\ref{sec:target} to~\ref{sec:readout} take the four stages in turn and settle one part of the design at each. Section~\ref{sec:chiku} places all of these choices on a common scale, assembles Chiku from them and compresses it. Section~\ref{sec:equal} measures what Chiku can do for its size, against six published encoders that include the recently released base version of Meta's Universal Brain Model. Section~\ref{sec:next} then turns the principles toward the future: a new encoder gives state, event and location their own paths, and the evidence from the whole study is condensed into design rules, each with its strength and the conditions under which it should not be applied.

\subsection{Relation to earlier work}
Several studies have examined parts of this question. SpecBraM compared band-power and waveform targets for sleep staging~\citep{xie2026specbram}, and others have compared pretraining objectives more broadly~\citep{niu2026empirical} or documented the bias of waveform reconstruction toward slow, high-amplitude activity~\citep{kommineni2026aperiodic,aquilue2026spectral}. PRATIBHA-2, published as MANAS-2, combines spectral and temporal constraints in one model~\citep{kulkarni2026manas2}. LaBraM and MIND-EEG have been scaled in data and parameters~\citep{pan2026labramscale,chen2026mind}, the Universal Brain Model (UBM) extends pretraining to five types of brain recording~\citep{banville2026universal}, and the value of more participants, better selected sessions or distilled data has been studied separately~\citep{bomatter2025diversity,jiang2025sessions,tang2026eegdlite,nunes2026scaling}. Large evaluations have compared finished models across tasks and protocols~\citep{chen2026arena,liu2026compass,kuruppu2026review}, and recent audits ask how much of a score comes from pretraining or from the identity of the participant~\citep{mayelasserre2026perils,lin2026identity}. Our contribution is to vary these choices within one code base, to follow the same encoders from the loss through to the classifier, and to carry the conclusions into a model whose strengths and weaknesses can be traced to them.

\section{How the study was built}\label{sec:design}
\subsection{One encoder, one change at a time}\label{sec:encoder}
\begin{figure}[htbp]\centering
\includegraphics[width=.995\linewidth]{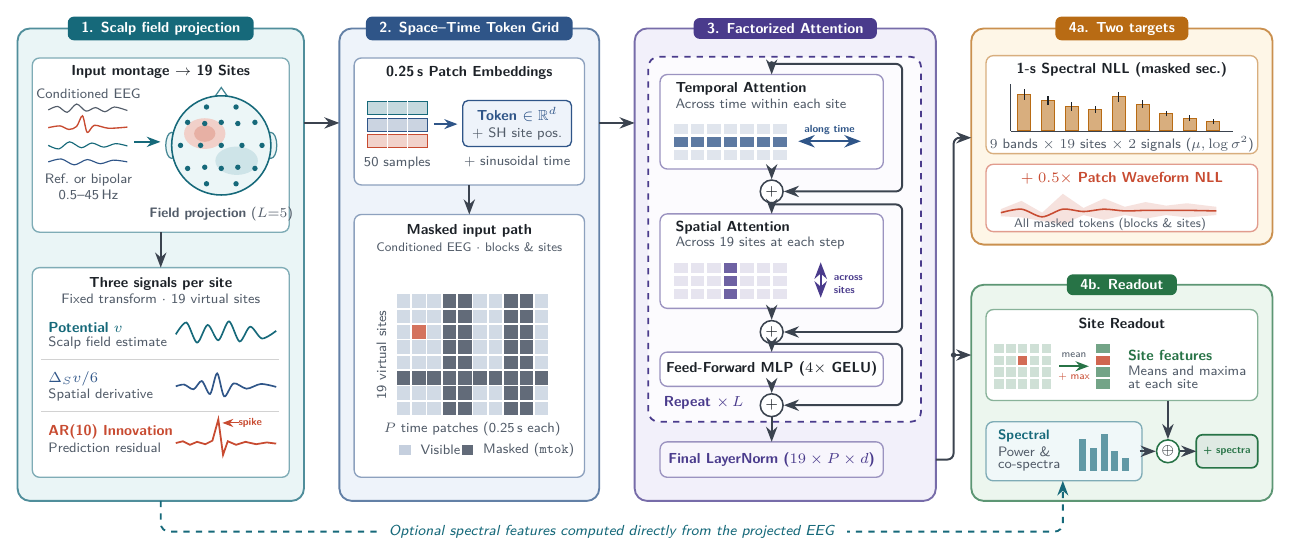}
\caption{\textbf{The common encoder, which became Chiku.} The model reads 250-ms patches of three signals at each site. During training, the visible input and the complete signal used for targets follow separate paths. During transfer, the prediction heads are removed, the full recording is encoded and the tokens are summarized. The lower path supplies optional spectral features.}\label{fig:arch}
\end{figure}

Most experiments vary one property of a common encoder (Fig.~\ref{fig:arch}). Its first task is to make recordings comparable. A hospital may store voltage differences between pairs of electrodes, while a laboratory stores each electrode against a common reference. We treat every channel as a measurement of one smooth field over the scalp~\citep{nunez2006electric} and estimate that field. Let $M$ hold the measurement rows in a basis of 35 real spherical harmonics of degrees 1--5, where the row of a bipolar channel is the difference between its two electrodes. Given voltages $x(t)$ and a diagonal prior $\Lambda$ with weights proportional to $1/[\ell(\ell+1)]$ at degree $\ell$, the coefficients are
\[
 \widehat c(t)=\Lambda M^\top (M\Lambda M^\top+0.02I)^{-1}x(t).
\]
We read this field at 19 standard 10--20 sites, so that a given position means the same thing in every recording. The projection cannot create detail, and a site interpolated from two channels carries less information than one that was measured.

Each site contributes three signals: the potential, its surface Laplacian, which sharpens spatial detail, and the residual of a tenth-order autoregression, which highlights what the recent past does not explain. A ten-second window at 200\,Hz becomes 40 patches at each of 19 sites. Every block attends along time within a site, then across sites within a moment. This factorized form needs $19(40^2)+40(19^2)=44{,}840$ attention scores per head, against $760^2=577{,}600$ for joint attention over all tokens, and follows other axis-wise designs~\citep{wang2025cbramod,jain2026axon}. It is the first source of Chiku's economy. Sizes S, M and L have 2.51, 8.48 and 23.74 million parameters.

Neighboring electrodes record nearly the same thing. On the LEMON recordings~\citep{babayan2019lemon}, a linear model could fill in one missing channel in unseen participants with $R^2=0.855$. Asked to fill the middle of a 1.5-second gap across all channels, it managed $R^2=-0.034$. Hiding single channels would therefore let the model succeed by interpolation. We hide blocks of four to ten patches across the whole scalp, plus two to four entire sites.

\subsection{From a broad screen to a final model}
The study trained 963 encoders and compared them with 111 that were never trained (Table~\ref{tab:study}). It began with a broad, exploratory screen that narrowed down the candidates. The comparisons that mattered were then repeated under stricter rules: hidden samples could no longer influence the visible input, evaluation participants were excluded from pretraining, and the training budget was no longer capped. Chiku comes from this controlled part, as does every comparison on test participants. A final set of experiments returned to the choices that remained uncertain and tested the three-branch encoder. It used only participants outside the test sets, for every decision and every score.

\begin{table}[htbp]\centering
\caption{\textbf{The 1,074 encoders in the study.} A run is one initialization trained under one configuration. Testing the same weights on another task, or with another readout, does not add a run. The Supplement refers to the three parts of the study as stages 1 to 3.}\label{tab:study}
{\small\setlength{\tabcolsep}{4pt}\renewcommand{\arraystretch}{1.14}
\begin{tabularx}{\linewidth}{@{}lrr>{\raggedright\arraybackslash}X@{}}
\toprule Experiment & Trained & Untrained & What was varied\\\midrule
\multicolumn{4}{@{}l}{\textit{Stage 1, broad screen}}\\
\quad Screen and factorial & 520 & 93 & Length, target, optimizer, backbone, data, size\\\addlinespace[2pt]
\multicolumn{4}{@{}l}{\textit{Stage 2, controlled study}}\\
\quad Target and loss & 33 & 6 & Eleven combinations of target, loss, mask and input\\
\quad Compute and updates & 128 & 12 & Size at a fixed compute budget or fixed update count\\
\quad Data supply & 84 & 0 & Archive hours, number of identifiers, source\\
\quad Transfer, public archive & 39 & 0 & Encoders trained only on public recordings\\
\quad Transfer, multi-site archive & 75 & 0 & Size, target, optimizer and duration\\
\quad Compression & 50 & 0 & Five sizes, distilled or trained directly\\
\quad Tracked runs & 6 & 0 & Learned or fixed error variance, tested eight times each\\\addlinespace[2pt]
\multicolumn{4}{@{}l}{\textit{Stage 3, follow-up on development participants}}\\
\quad Single changes to Chiku & 18 & 0 & Input, target weight, window length, attention\\
\quad Three-branch encoder & 10 & 0 & Branches, input alignment, size\\\midrule
\textbf{Total} & \textbf{963} & \textbf{111} & \\
\bottomrule\end{tabularx}}
\end{table}

\subsection{Recordings and training exposure}
The public pool of the controlled study used EEG from Temple University Hospital (TUH)~\citep{obeid2016tuh}. After we excluded 382 evaluation participants and screened out artifacts, it contained 660.5 training hours. The multi-site pool combined TUH with three Indian clinical collections and three OpenNeuro studies, giving 5,314.8 training hours under 10,223 archive identifiers. Recordings were bandpass filtered at 0.5--45\,Hz, resampled to 200\,Hz and clipped at $\pm3{,}000\,\mu$V. Supplement~S1 describes the filters, the exclusions and the limits of matching individuals across archives.

The phrase ``more data'' can refer to a larger archive or to a longer run, and we state both throughout. The archive is measured in hours, and the run in the number of ten-second windows drawn from it with replacement. A run of 6,250 updates at batch size 128 draws 800,000 windows whatever the size of the archive.

\subsection{Evaluation}\label{sec:measure}
\paragraph{Ten tasks.} We freeze the encoder and fit a class-balanced linear classifier to its features. Training and test participants never overlap. Four tasks are clinical: abnormal recordings (TUAB)~\citep{lopez2015tuab}, seizures at two centers (TUSZ and Siena)~\citep{shah2018tusz,detti2020siena} and pathological slowing (TUSL)~\citep{vonweltin2017tusl}. One is sleep staging (Sleep-EDF)~\citep{kemp2000sleepedf}. The other five depend on movement and brief responses. Two are motor imagery (BCI-IV-2a and PhysioMI)~\citep{brunner2008bci2a,schalk2004bci2000}, and three are responses to single stimuli or movements from ERP CORE~\citep{kappenman2021erpcore}: the P300, the lateralized readiness potential (LRP) and the N2pc. We report the area under the receiver operating characteristic curve (AUROC) for abnormality, seizures and evoked responses, and balanced accuracy for the rest, both on a 0--100 scale. The overall score is the plain average of the ten. It mixes metrics with different chance levels, so individual tasks are shown beside it.

\paragraph{Readouts.} An encoder turns ten seconds of EEG into 760 vectors, one for each site and patch. The \emph{global} readout averages them and may add their maximum. The \emph{site} readout keeps a separate mean and maximum for each of the 19 sites. The \emph{full} readout also keeps up to eight time bins per site and every principal component. Some comparisons add 942 spectral features computed directly from the EEG, and we say so where they do.

\paragraph{Published encoders.} We compare with PRATIBHA-2~\citep{kulkarni2026manas2}, AXON~\citep{jain2026axon}, the Universal Brain Model~\citep{banville2026universal}, REVE~\citep{elouahidi2025reve}, CBraMod~\citep{wang2025cbramod} and LUNA~\citep{doner2025luna}. Some of us are also authors of PRATIBHA-2 and AXON. For the Universal Brain Model we use the version that Meta has released, called \emph{UBM base} here, with 85.4 million parameters in its EEG path. Its pretraining included, without labels, recordings from several of our evaluation datasets (Section~\ref{sec:limits}).

\paragraph{EEG-ness.} We also wanted a signal that is available early and needs no task labels. EEG-ness~\citep{lahiri2026eegness} takes a window of EEG and two others from the same person, changes one of the two in a controlled way, and asks whether the encoder now places it further from the first. The \emph{state} score uses shifts in vigilance and eye opening. The \emph{event} score inserts or removes an epileptic discharge. The \emph{location} score reflects a discharge from one hemisphere to the other at fixed energy. Their average is $\standaloneeta$, and zero means that the encoder did not register the change. We write $\etadev$ for the half of the benchmark used for development and $\etatest$ for the other half.

\paragraph{Pairs.} Most conclusions rest on paired runs that share everything except one choice, including the seed. We give the mean difference and the number of pairs that agree on its direction. Seeds describe variation in training and carry no information about variation between hospitals.

\section{The target decides what is learned}\label{sec:target}
The first stage at which information can be lost is the training objective, so the study begins there. The question is what an encoder should be asked to predict if it must later serve sleep, seizures and movement alike.

\subsection{Band power keeps state, the waveform keeps timing}\label{sec:both}
The common encoder can answer two questions about what was hidden. For every fully hidden second, a spectral head predicts nine band powers of the potential and of the Laplacian at each site. For every hidden patch, a waveform head predicts its 50 voltage samples. Each head predicts a mean $\mu_j$ and a log variance $v_j$ for its target $y_j$, scored by a Gaussian negative log-likelihood (NLL) over the supervised values $J$:
\[
 \mathcal L_J=\frac{1}{2|J|}\sum_{j\in J}\left[v_j+e^{-v_j}(y_j-\mu_j)^2\right],
 \qquad \mathcal L_{\rm dual}=\mathcal L_{\rm spectrum}+\tfrac12\mathcal L_{\rm waveform}.
\]
The alternative is ordinary mean squared error (MSE), which treats every error alike.

\plotresult{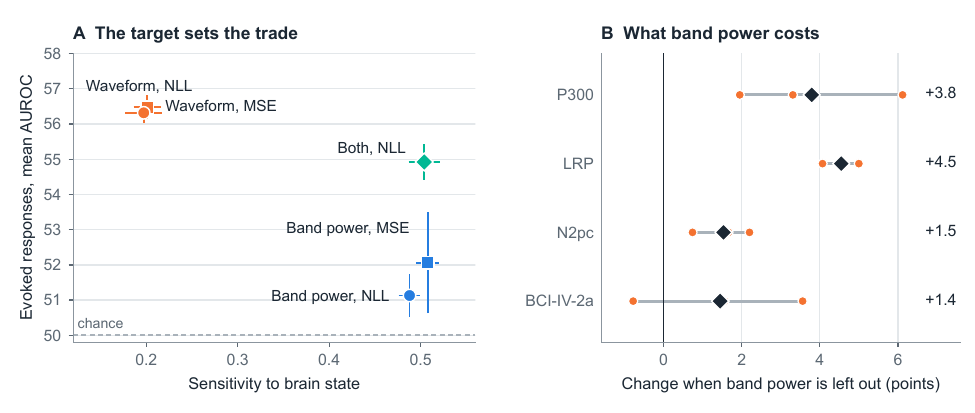}{\textbf{What the target keeps and what it costs.} A, Size-S encoders with three seeds each. The horizontal axis is the state component of $\etadev$. The vertical axis is the mean of the P300, LRP and N2pc on test participants with the site readout. The four single-target models predict whole hidden seconds. Bars show one standard error. B, Pairs of encoders that are identical except for the band-power term, scored on validation participants with the full readout. Orange dots are the three seeds and diamonds are means.}

The two targets keep different things (Fig.~\ref{fig:target}A). With NLL, predicting band power gave a state sensitivity of 0.488 and an evoked-response score of 51.13, close to chance, whereas predicting the waveform gave 0.197 and 56.32. Predicting both gave 0.504 and 54.92. The combined model kept all of the sensitivity to state and recovered 3.79 of the 5.19 points that band power alone had given up, or 73\%.

The remaining 27\% is a real cost. When evoked responses are read with their timing intact (Section~\ref{sec:time}), leaving band power out of the loss raised the P300 by 3.79 points on average, the LRP by 4.55 and the N2pc by 1.53, and all nine paired differences were positive (Fig.~\ref{fig:target}B). We later asked how much of this could be recovered without giving up band power. Raising the weight on the waveform eightfold improved the LRP by 2.1 points and slowing by 2.5, but the P300 by only 0.3. A plain waveform model, which also differs in attention, mask and input, was 7.2 points better on PhysioMI, 3.3 on the LRP and 2.5 on the P300, and 7.6 worse on sleep staging and 3.8 on TUSZ (Supplement~S11). Adjusting the balance of the loss moves an encoder along this trade without removing it, and Section~\ref{sec:three} returns to the problem with a different architecture.

Scrambling the phase of each P300 trial while preserving its spectrum~\citep{prichard1994surrogates} confirmed that these differences concern timing. The waveform model lost 5.84 points and the dual model only 0.89, while shifting trials by 100\,ms cost the dual model 3.72. The dual model is thus sensitive to when a response occurs, and it depends less than the waveform model on exact phase relationships. Alignment to patch boundaries may also play a part.

\subsection{Learning the error variance}\label{sec:variance}
A target also needs a rule for weighing errors. Learning the variance lets the model declare that something is hard to predict, and an error it expected then counts for less. This matters because EEG amplitudes vary over orders of magnitude. Under MSE, a seizure pushed on the encoder 8.19 times as hard as quiet background did. Under NLL, the ratio was 1.20.

The effect on transfer depended on the target. For waveform prediction, learning the variance raised TUAB by 6.5 points, TUSZ by 8.7 and sleep staging by 7.2, in all three seed pairs each, and lowered PhysioMI by 5.3. For band power, which is already on a logarithmic scale, it made no consistent difference to transfer ($-0.13$ points on average), although it raised sensitivity to events from 0.120 to 0.169. The benefit was therefore largest for the target with the heavier tails.

\subsection{The best architecture depends on the target}\label{sec:arch}
Architectures are often ranked as though the ranking were a property of the network. We trained four families twice, once to reconstruct randomly masked patches of the waveform, which is the common recipe, and once to predict band power inside longer hidden blocks. The ranking reversed (Table~\ref{tab:archscreen}). A state-space model led on the first task and came last on the second, while factorized attention did the opposite.

\begin{table}[htbp]\centering
\caption{\textbf{The ranking of backbones reverses with the pretraining task.} Gain in $\etadev$ over the untrained model, mean and standard error across three paired seeds, 400,000 windows each. Target, mask and loss change together between the two columns (broad screen).}\label{tab:archscreen}
{\small\renewcommand{\arraystretch}{1.15}
\begin{tabular*}{\linewidth}{@{\extracolsep{\fill}}lrr@{}}
\toprule Backbone & Random masks, waveform & Block masks, band power\\\midrule
State space & $\mathbf{0.106}\pm0.012$ & $0.118\pm0.006$\\
Temporal convolution & $0.082\pm0.021$ & $0.134\pm0.005$\\
Joint attention & $0.070\pm0.012$ & $0.131\pm0.016$\\
Factorized attention & $0.065\pm0.018$ & $\mathbf{0.173}\pm0.008$\\
\bottomrule\end{tabular*}}
\end{table}

An architecture ranking is therefore only meaningful together with the task used for pretraining. Factorized attention gave the largest gain in the screen, and it keeps every scalp site separate, which later proved to matter. The four families also differ in cost and parameter count, so this is a choice for our setting and leaves open how the others would fare with more tuning.

\subsection{Mask and input}\label{sec:inputs}
Two further parts of the encoder began as ideas that seemed physiologically sensible, and the evidence for them is weaker.

The block mask was introduced to prevent interpolation between neighboring electrodes. For band power it is a natural fit, because the target is defined over whole seconds. For plain waveform reconstruction, however, blocks were slightly worse than random patches in all three pairs ($-1.00$ points), with losses of 6.1 on BCI-IV-2a and 3.8 on sleep staging. The mask is therefore best chosen together with the target.

The three input signals fared less well. Under waveform reconstruction, giving the encoder the potential alone was at least as good as adding the Laplacian and the autoregressive residual (0.62 points better on average, in two of three pairs). When we repeated the test with the dual target, a single raw stream scored higher on nine of ten validation tasks at size S and on eight of ten at size M, by 0.9 and 1.0 points on average. The gains were largest on the P300 (3.2 and 3.4 points) and PhysioMI (3.7 and 2.2). Because the Laplacian is a fixed transform of the potential, the network can compute it when it is useful, and supplying it in advance adds no new information. This result arrived after Chiku had been trained, and it is the first change we would make in a successor.

At the end of this stage the design has a dual target with learned variance, block masks and factorized attention. What it needs next is a budget that lets it learn.

\section{The budget must be large enough to be used}\label{sec:scale}
Size, data and training time are usually increased together, which makes it hard to say which of them helped. We varied them separately and then in combination.

\subsection{Size}
A large model costs more per update, so it completes fewer updates within a fixed computing budget. We compared sizes both ways (Fig.~\ref{fig:budget}), using band-power prediction as a single target.

\plotresult{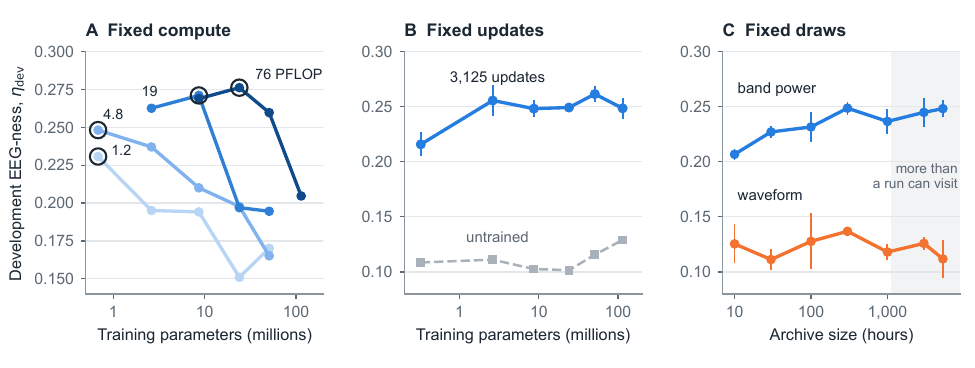}{\textbf{Size and data under three budget rules.} A, Each line follows one training budget for band-power prediction, in quadrillions of floating-point operations (PFLOP). Rings mark the highest mean at each budget. B, Every trained model receives 3,125 updates. The dashed line shows an untrained model of each size. C, Every run draws 400,000 windows from archives of different sizes. The shaded region begins at 1,111 hours, the most that such a run can visit. Parameter counts include prediction heads. Bars show one standard error over seeds.}

At a \emph{fixed computing budget}, the best size grew with the budget, as expected, but the training loss and EEG-ness disagreed about where the optimum lay. At 19.08 PFLOP the loss chose S while $\etadev$ chose M.

At a \emph{fixed number of updates}, most of the apparent weakness of large models disappeared. The largest, with 114 million training parameters, scored 0.205 after the 1,140 updates its compute budget allowed. Given 3,125, it reached 0.248, at a cost of 209 PFLOP. The S model reached 0.256 on the same schedule for 4.76. The large models had been undertrained, and training them for as many steps as the small ones brought them level without putting them ahead. This was the first sign that a compact encoder might be enough.

\subsection{Data}
We varied the archive from ten hours to the full 5,315 while drawing 400,000 windows every time (Fig.~\ref{fig:budget}C). For band-power prediction, moving from ten to 300 hours raised $\etadev$ from 0.207 to 0.249. Moving from 300 to 5,315 brought no further change (0.248). Part of the explanation is arithmetic, since in 400,000 draws a run can visit at most 1,111 distinct hours, or 21\% of the full archive. The number of planned draws therefore sets a ceiling on how much archive is worth assembling. Whether the unused hours would help a longer run remains open, and models trained at much larger scale suggest they can~\citep{pan2026labramscale,chen2026mind}.

What the archive contains mattered more than its size, and in a way that depended on the target. In pools matched at 500 hours and 2,000 identifiers, band-power prediction transferred best from TUH and waveform prediction from the Indian clinical pool, though these are single-seed estimates. With matched seeds and 800,000 draws, replacing TUH by the multi-site archive changed the ten-task average of learned features by $+0.21$ points, which is within its error. The average conceals a redistribution. At size M the broader archive raised slowing and lowered seizure detection in Siena, in every seed pair (Supplement~S5). An encouraging corollary is that public data alone supports most of the performance we observed.

\subsection{Optimizer and duration, and their interaction with size}\label{sec:grid}
With the target and the archive settled, we trained 36 dual-target encoders that cross three sizes, two optimizers (AdamW and Muon~\citep{jordan2024muon}) and two schedules of 6,250 and 12,500 updates, with three seeds each. Learning rates were scaled with width~\citep{yang2021mup}.

Muon transferred better than AdamW in all 18 matched pairs, by 1.09 points on average. Doubling the schedule helped in 16 of 18 pairs, by 0.82 points, and moving from S to L, with 9.5 times the parameters, helped in 11 of 12, by 0.65.

The three also interact. Under Muon with the short schedule, moving from S to L changed the score very little (67.91 to 67.95), whereas with the long schedule it added 0.62 points (67.84 to 68.46). An experiment limited to the short schedule would have concluded that size does not matter. Size also has to be weighed against its cost. With spectral features added, S trained on 1.6 million windows scored 68.46 for 19.16 PFLOP, and L trained on half as many scored 68.11 for 88.30. A small model trained for longer thus outperformed a large one trained briefly, at less than a quarter of the cost.

The budget for Chiku follows from these results. It uses Muon and the long schedule, and it keeps to modest sizes, because doubling the schedule had returned more than multiplying the parameters by 9.5.

\section{Choosing a model before the labels arrive}\label{sec:stop}
Every comparison so far presumes that the better of two encoders can be recognized. During pretraining there are no labels, and developers rely on the loss. We asked when the loss can be trusted, and whether a score designed for EEG can add to it.

\subsection{The loss is informative once training is complete}
The 18 pairs above that differ only in the length of their schedule allow the same comparison to be made twice. At 6,000 updates the short schedule had the lower loss in 14 pairs and would have been chosen (Fig.~\ref{fig:loss}). Once both runs had finished, the long schedule had the lower loss in all 18. The early comparison mainly reflected which run was closer to the end of its learning-rate decay.

\plotresult{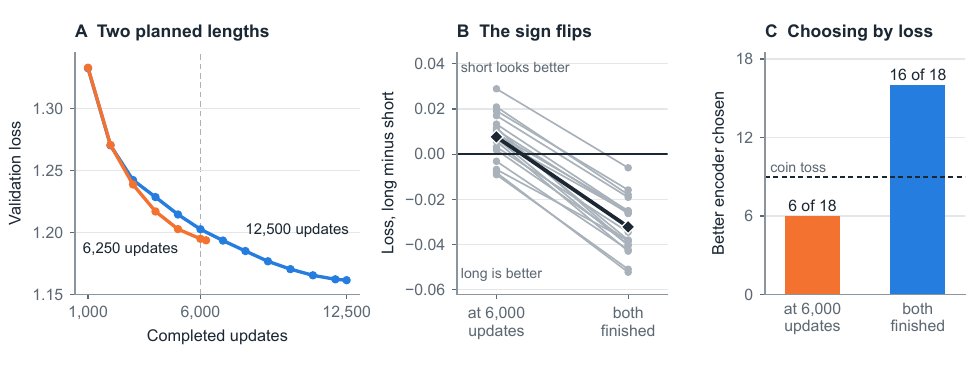}{\textbf{The same loss gives opposite advice before and after training ends.} A, Mean validation loss over 18 pairs of runs. B, Loss of the long schedule minus loss of the short one. Gray lines are pairs and diamonds are means. The first comparison is made at 6,000 updates in both runs, the second at the end of each schedule. C, How often the run with the lower loss was also the better encoder on the ten-task average.}

Transfer agreed with the later comparison. Choosing by loss at 6,000 updates identified the better encoder in 6 pairs of 18, and choosing at completion identified it in 16. This caution applies to comparisons across schedules. Within a schedule the loss was more dependable: Muon had lower loss than AdamW at every check, and Muon also transferred better.

\subsection{Tasks peak at different times within a run}\label{sec:tracking}
To see how transfer changes \emph{during} training, we ran six short runs on public data and tested each one eight times, starting before the first update. The runs form three pairs. Within a pair, one model learned the variance of its errors and the other had it fixed. Everything else, down to the order of the data, was the same.

\plotresult{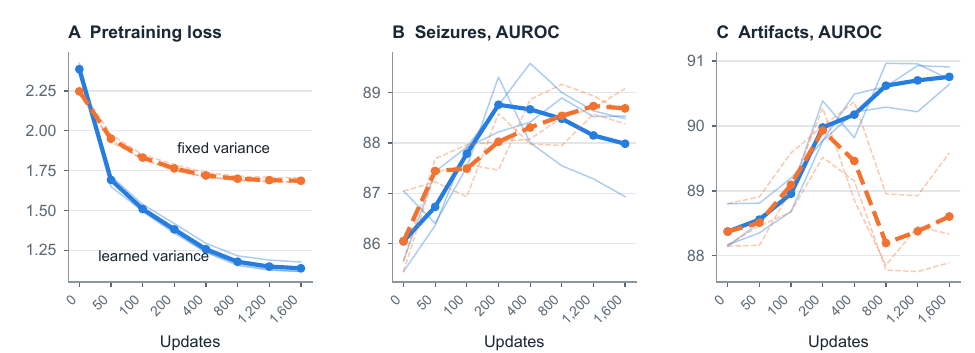}{\textbf{A falling loss can conceal a trade between tasks.} Thin lines are single runs and thick lines are means of three. Blue shows learned variance and dashed orange the matched control with fixed variance. A, Loss on the same validation windows and masks throughout. The two objectives have different scales. B and C, Frozen classification of test windows as seizure or background and as artifact or clean. Horizontal spacing shows the order of checks.}

In all six runs the loss was lowest at the final update. In five of them seizure detection had already peaked (Fig.~\ref{fig:within}). With learned variance, between updates 200 and 1,600 the mean loss fell from 1.381 to 1.137. Over the same stretch, seizure AUROC slipped from 88.76 to 87.98 while artifact AUROC rose from 89.98 to 90.76. Beneath one improving curve, two clinical tasks were moving in opposite directions.

These changes are small, and the starting point explains why. With random weights the classifier already reached 86.04 for seizures and 88.37 for artifacts. Much of what separates these events is available to a supervised classifier before any pretraining. Without the untrained controls, a score of 88 could easily be credited to pretraining.

The same runs show the limits of the variance that the model learns. It reduces the influence of whatever is hard to predict, which is welcome for artifacts but carries a risk for seizures. The weight on waveform errors fell from 9.64 on background to 2.67 during seizures. At the end of training, learning the variance had improved artifact AUROC in all three pairs ($+2.15$ points, 95\% participant bootstrap interval 0.99 to 3.61) and lowered seizure AUROC in all three ($-0.71$, interval $-1.91$ to 0.50, which includes zero). Under a waveform target the same change had brought a large gain for seizures (Section~\ref{sec:variance}). With the dual target, band power probably secures that gain already, leaving only the smaller cost. Predicted variance should also not serve as an automatic quality filter. With the cutoff at the 90th percentile of the development data, such a filter flagged 17.7\% of artifact windows and 14.4\% of seizure windows, one in seven. Such windows should be sent for review and never silently discarded.

\subsection{How far a label-free score can go}\label{sec:compass}
If the loss says little about individual tasks, a score built around the properties of EEG might say more. EEG-ness guided our early screen, and its value can now be assessed by comparing its state component with transfer across the 87 configurations tested on all ten tasks (Fig.~\ref{fig:screening}).

\plotresult{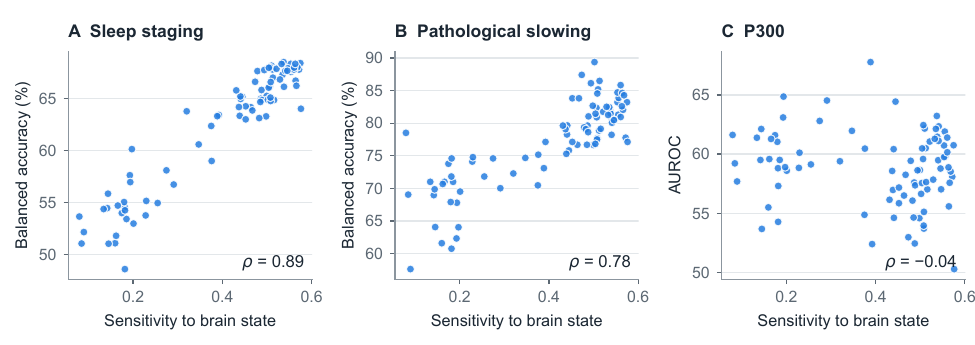}{\textbf{State sensitivity forecasts some tasks and says nothing about others.} Each point is the mean of one configuration. The horizontal axis is the state component of $\etadev$. The vertical axes show frozen transfer from learned site features. Correlations are Spearman's $\rho$ over all 87 configurations.}

It worked well for tasks that depend on sustained activity. State sensitivity tracked sleep staging ($\rho=0.89$) and pathological slowing ($\rho=0.78$). The relation also extended to unseen encoders. When a whole series of experiments was held out at a time, a line fitted to the others predicted sleep staging to within 1.32 points on average, compared with 5.31 for guessing the mean. For slowing the figures were 3.33 and 5.34.

For evoked responses it was uninformative ($\rho=-0.04$ with the P300), and the composite could mislead. In 13 matched comparisons where a design change improved transfer, $\etatest$ \emph{fell} in ten. In the early screen it ranked Muon below AdamW. We kept both, and the transfer tests later favored Muon in every pair. When we used it to choose among saved checkpoints of two later encoders, it selected an earlier checkpoint each time, with changes of $+0.42$ and $+0.15$ points in the development score when signal features were included and $-0.07$ and $-0.61$ when they were not. Two runs are too few to settle the matter.

The pattern has a likely explanation. EEG-ness measures distances in which every feature counts equally, whereas a trained classifier can select a few useful features and ignore the rest. The score therefore reflects what dominates a representation, which is usually state, and it misses what is present but small. It is well suited to shortlisting encoders for sleep and slowing before labels are available, and it should be left out of decisions about optimizers and evoked responses. For Chiku we compared only finished schedules and confirmed each choice by transfer.

\section{A classifier can only use what the readout passes on}\label{sec:readout}
A well-trained encoder can still appear weak if its output is summarized carelessly. The readout often receives a single line in a methods section, yet it decided several of our conclusions, and it gave Chiku the largest gain that came without any training.

\subsection{The readout can reverse a design conclusion}
The effect of adding waveform prediction to the medium model trained with Muon illustrates the point. When all features were averaged over the scalp and over time, the addition cost 1.26 points, and when the maximum was included it still cost 1.05. When a separate mean and maximum were kept at each scalp site, the same addition gained 1.30 points. The weights are identical in all three cases. Across six matched comparisons, adding waveform prediction helped in all six when sites were kept and in two when they were averaged (Supplement~S4). Averaging had hidden the benefit of our own training objective.

\subsection{Preserving location}
Keeping sites separate gives the classifier 20 times as many inputs, which alone might explain the gain. As a control, we compressed every readout to exactly 128 numbers and also built a decoy in which each window keeps the same site features in a shuffled order, so that the classifier no longer knows which feature came from where.

\plotresult{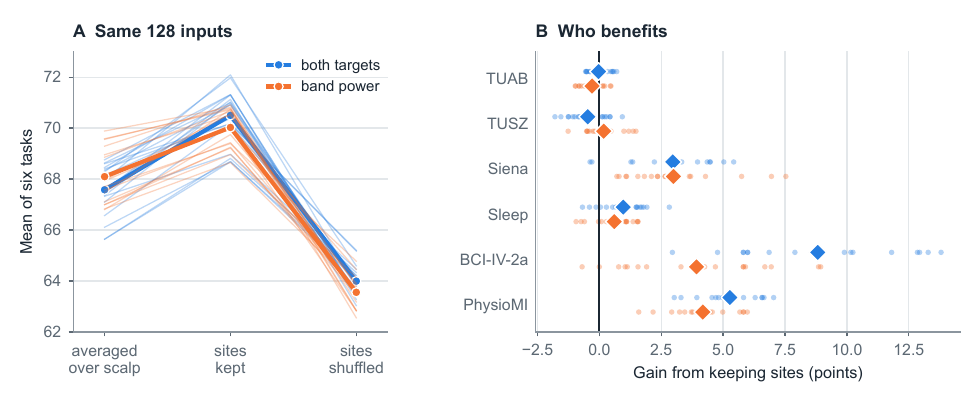}{\textbf{Location carries the gain.} All readouts are compressed to 128 inputs. A, Thin lines follow single encoders and thick lines are means over 18 encoders trained on both targets and 18 trained on band power alone. B, Change from the global to the site readout on each task. Small dots are encoders and diamonds are means.}

The controls point to location (Fig.~\ref{fig:sites}). Averaged over six tasks, the 18 dual-target encoders scored 67.58 with global features, 70.50 with sites kept and 63.99 with sites shuffled. All 36 encoders did best with sites intact. The gain also appears where physiology predicts it. Imagining a left- or right-hand movement changes opposite sides of the scalp, and motor imagery improved by 8.82 points on BCI-IV-2a and 5.27 on PhysioMI. Abnormality ($-0.03$) and seizure detection in TUH ($-0.47$), which ask whether something is present and not where, did not improve.

\subsection{Preserving time within the window}\label{sec:time}
The site readout still averages over time. A response at 300\,ms and one at 700\,ms then look alike, which is a poor way to detect a P300. It also reduces the features to their 256 largest principal components, which favors whatever varies most over whatever is most useful. We undid the two steps one at a time on validation participants, for our encoders, for four published ones and for the raw voltage at the same 19 sites (Fig.~\ref{fig:readout}).

\plotresult{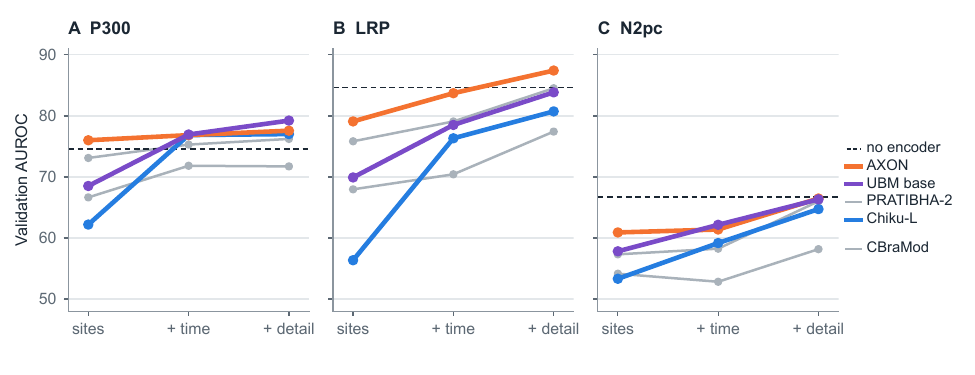}{\textbf{Restoring what the readout discards.} Validation AUROC with every encoder frozen. ``Sites'' keeps the mean and maximum over time at each site. ``+ time'' keeps eight 250-ms bins per site. ``+ detail'' also keeps every principal component. The dashed line applies the last classifier to the voltage itself, with no encoder. One checkpoint per model, seven or eight participants per task. Supplement~S8 gives all values.}

The scores rose steeply with no change to the weights. Chiku-L went from 62.20 to 77.02 on the P300, from 56.36 to 80.74 on the LRP and from 53.32 to 64.73 on the N2pc. For the P300, order in time was what mattered. The LRP and N2pc also needed the small components. Both are slight voltage differences between the hemispheres, exactly the kind of signal that a compression step discards first. An encoder that looked almost blind to these responses had been representing them all along.

The published encoders gained as well, but they had less to recover. AXON already reached 79.10 on the LRP with the site readout, and rose to 87.43. One likely reason is that its tokens span a full second, four times longer than ours, so timing within that second is written into the features and survives an average. With every encoder read out fully, the P300 gap between AXON and Chiku-L shrank from 13.8 points to 0.6. The LRP gap shrank from 22.7 to 6.7 without closing. The first difference lay mostly in our readout. What remains of the second lies in our encoder, and Section~\ref{sec:both} identifies one cause, the band-power term. UBM base showed the same pattern and rose from 68.52 to 79.23 on the P300, the highest score in this comparison.

The raw voltage is a demanding reference. The same classifier with no encoder reached 74.60 on the P300, 84.66 on the LRP and 66.70 on the N2pc. The largest gain of any encoder over the signal it was given was 4.6 points. A comparison between foundation models that omits this reference can report progress where there is little.

\subsection{Participant alignment as a second view}\label{sec:align}
Differences between people can also stand between the encoder and the classifier. Skull thickness and electrode contact vary for reasons unrelated to any task. A common remedy multiplies each person's recordings by the inverse square root of their covariance, so that everyone shares the same spatial statistics. We rescale the result to keep each person's overall amplitude. The method needs no labels, although it does use all of a person's unlabeled windows at once.

We gave five frozen encoders the original recording, the aligned one, or both, using the development participants described in Section~\ref{sec:equal}. Replacing the original by the aligned version lowered the ten-task mean for four of them, by between 1.1 and 6.3 points, and left UBM base about where it was ($+0.2$). Offering both raised the mean for four of the five, by 0.4 to 2.1 points, and left Chiku-L 0.7 lower. On BCI-IV-2a the second view was worth 5.2 points to AXON (56.40 to 61.56), 4.7 to UBM base (58.28 to 62.97) and 2.9 to PRATIBHA-2 (58.93 to 61.86). Used alone, the aligned version lowered abnormality, seizures in TUSZ, slowing and the P300 for all five encoders and left sleep staging unchanged. It evens out the differences in amplitude between scalp sites, which these tasks appear to use. The aligned recording is therefore best added as a second view, and the original should always be kept.

\section{From the findings to Chiku}\label{sec:chiku}
The four stages have now each given an answer. This section weighs those answers against one another, assembles the model they describe and then asks how far it can be compressed.

\subsection{Which choices matter most}\label{sec:atlas}
Figure~\ref{fig:atlas} collects every choice for which we have matched pairs tested on all ten tasks, and expresses each as a change in points using learned features alone.

\plotresult{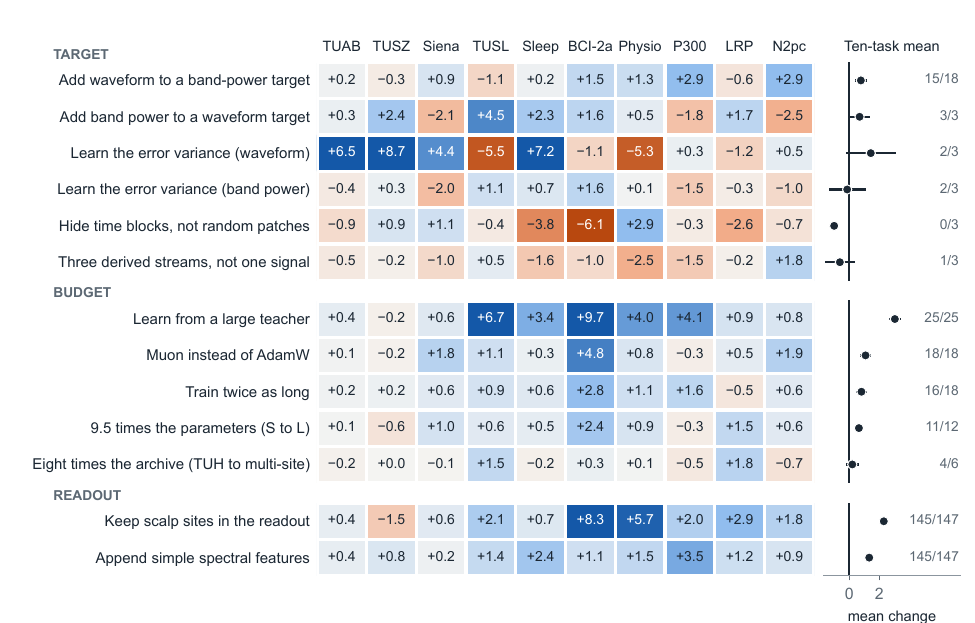}{\textbf{A map of design choices.} Each cell is the mean paired change in the test score when the choice on the left is made and nothing else is altered. Blue is a gain and orange a loss. The right-hand column gives the change in the ten-task mean with a 95\% normal interval over pairs, and the number of pairs in which it rose. All rows use learned features with the site readout, except the two readout rows, which vary it. The pairs reuse checkpoints and are not independent across rows. Supplement~S4 gives every value.}

Three observations follow. First, the choices fall into two kinds. Some are \emph{defaults}: Muon, longer training, imitation of a teacher and a readout that keeps sites gave gains that were consistent across pairs, with only small costs on individual tasks. Others are \emph{trades}: every choice about the target helps some tasks at the expense of others, so its average says little. Learning the variance of a waveform target gains 1.44 points on average, the sum of large gains on abnormality, seizures and sleep and large losses on PhysioMI and slowing.

Second, the effects are not ordered as current practice would suggest. Keeping scalp sites in the readout, which costs nothing and can be applied to any finished model that exposes them, was worth 2.30 points. Increasing the encoder 9.5 times was worth 0.65, and increasing the archive eight times was worth 0.21. These figures hold within our range of sizes and budgets, and larger programs may find more in scale. Within that range they make the case for a small model that is well designed over a large one that is not.

Third, the columns differ. Abnormality moved by less than half a point for almost every choice, so it can hardly discriminate between designs, although it is among the most widely reported benchmarks. BCI-IV-2a moved the most. A study limited to the first would conclude that design does not matter, and one limited to the second might overstate how much it does.

\subsection{The model}\label{sec:recipe}
Chiku combines the answers (Table~\ref{tab:recipe}). It predicts \emph{band power and waveform together}, so that it is rewarded for both sustained activity and brief events. It uses \emph{factorized attention}, so that each scalp site keeps its identity through the network, and it is \emph{read out site by site}, so that a classifier can compare regions. We trained it with Muon on 1.6 million windows from the multi-site archive. Among the 87 configurations tested on all ten tasks, Chiku-L had the highest overall score (68.79), and Chiku-M came within 0.20 points of it for 36\% of the training cost. Chiku-TUH denotes versions trained only on public data.

\begin{table}[htbp]\centering
\caption{\textbf{How the findings became Chiku.} The last column says what the completed study recommends for a successor.}\label{tab:recipe}
{\scriptsize\setlength{\tabcolsep}{4pt}\renewcommand{\arraystretch}{1.18}
\begin{tabularx}{\linewidth}{@{}>{\raggedright\arraybackslash}p{1.6cm}>{\raggedright\arraybackslash}p{4.55cm}>{\raggedright\arraybackslash}X>{\raggedright\arraybackslash}p{4.35cm}@{}}
\toprule Part & In Chiku & Reason & For a successor\\\midrule
Target & Band power and waveform, both with learned variance & Keeps state and most of the timing (Section~\ref{sec:both}) & Give events their own path, and add fine frequency\\
Architecture & Attention along time, then across 19 sites & Strongest with this target, and keeps location (Section~\ref{sec:arch}) & Keep\\
Input and mask & Three derived signals, blocks over the whole scalp & Physiology and interpolation controls (Section~\ref{sec:inputs}) & One raw signal, with the mask matched to the target\\
Optimizer & Muon with rates scaled by width & Better in every matched pair (Section~\ref{sec:grid}) & Keep\\
Budget & 1.6 million windows, 2.5 to 23.7 million parameters & Duration returned more than size (Section~\ref{sec:scale}) & Longer training first, then size\\
Selection & Finished schedules only & Midway comparisons misled (Section~\ref{sec:stop}) & Keep, with several frozen tasks tracked\\
Readout & Mean and maximum at each site, with time bins for brief responses & Location and timing survive (Section~\ref{sec:readout}) & Keep, and add an aligned view for movement\\
\bottomrule\end{tabularx}}
\end{table}

\subsection{Compressing it further}\label{sec:small}
The most effective use of a small budget was to imitate a model that had already been trained. We trained encoders of five sizes, from 40 thousand to 2.5 million parameters, on 400,000 windows, either with the dual target or by reproducing the features of a frozen Chiku-L. Imitation was better in all 25 seed pairs, by 3.04 points on average and by 9.7 on BCI-IV-2a. This is the largest effect of any training choice we measured. It is conditional on having the teacher, whose own training is not counted, and all students shared one teacher. The gain is consistent with work on distilling several published encoders into one~\citep{li2026shoulders}.

\plotresult{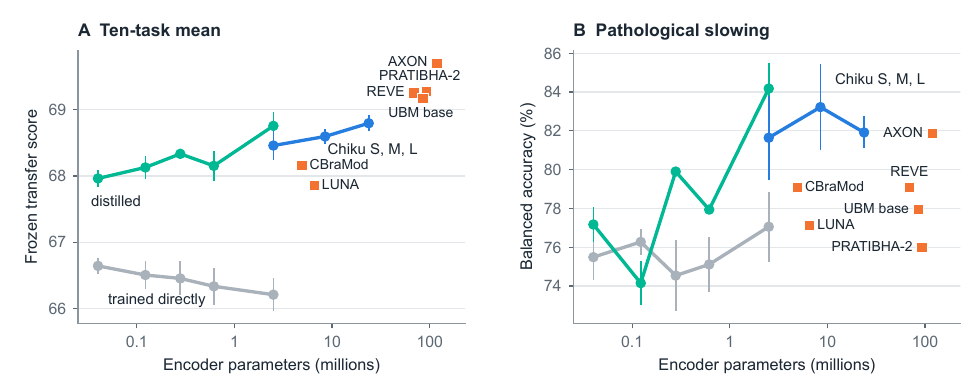}{\textbf{Performance against encoder size.} Frozen transfer on fixed test participants, with spectral features. Gray and green show the same sizes trained directly or by imitating a frozen Chiku-L, five seeds each. Blue shows Chiku S, M and L, three seeds each. Orange squares are published encoders. Bars show one standard error.}

The students keep most of what their teacher can do (Fig.~\ref{fig:size}). With 2.51 million parameters, the student of size S matched Chiku-L overall on fixed test participants (68.75 against 68.79) and finished within a point of AXON, which is 47 times larger. The t2 student has 122,448 parameters, about 194 times fewer than its teacher, and its overall score of 68.13 is level with that of CBraMod, which is 40 times larger. These scores include spectral features, which reach 66.98 by themselves. From learned features alone the two students scored 68.16 and 67.50, against 68.46 for Chiku-L. Compression was not free on every task. On slowing, t2 fell to 74.15 against 87.42 for its teacher, and the S student recovered most of the difference (84.18). The appropriate size therefore depends on the application.

These sizes matter in practice. On an Apple Silicon processor, encoding a ten-second window took a median of 35.97\,ms for L, 7.35\,ms for S and 3.16\,ms for t2. This excludes acquisition, filtering and classification, and real-time use would need its own test.

\section{What a compact encoder can do}\label{sec:equal}
We now compare Chiku with six published encoders, four of them about three to five times larger. The comparison becomes stricter as it proceeds. It starts from the default readouts on fixed test participants, then gives every encoder the same readout, then adds features that need no encoder, and finally allows the weights to adapt.

\subsection{Fixed test participants and default readouts}\label{sec:bench}
All models share identical splits, and three baselines use no pretraining: spectral features alone, a Riemannian classifier~\citep{barachant2012riemannian} and EEGNet trained from scratch on each task~\citep{lawhern2018eegnet}. In Table~\ref{tab:bench_main} each published encoder uses the global readout its interface provides by default, and Chiku uses its site readout. The controls named Wave and Spectral are our own models trained on a single target.

\resulttable[\scriptsize]{bench_main}{\textbf{Frozen transfer on fixed test participants, default readouts.} Overall is the mean of the ten tasks. Chiku and our controls use the site readout, published encoders use the global mean and maximum, and both add spectral features. Rows marked learned omit the spectral features, and rows marked global use the mean alone, without them. Multi-site Chiku and Flat-Wave M drew 1.6 million windows, public, spectral and block models 800,000 and students 400,000. Standard errors are over three initializations, five for students. Published encoders contribute one checkpoint each. Bold and underline mark the two highest values in each column.}

The overall scores are close. AXON came first (69.70), followed by PRATIBHA-2 (69.27), REVE (69.25), UBM base (69.17) and Chiku-L (68.79), with 118.6, 92.9, 69.2, 85.4 and 23.7 million parameters. Individual tasks show where the compact models are strong. The highest score of all on abnormality belongs to Chiku-S (92.58), and the highest on slowing to the distilled S model (84.18). Each has 2.51 million parameters. On BCI-IV-2a every Chiku model in the table finished above every published encoder, and Chiku-L led the best of them, UBM base, by 4.89 points. The larger models were ahead on evoked responses, where Chiku-L trailed AXON by 10.98 points on the P300 and 6.38 on the LRP.

A small network trained from scratch remains an important reference. EEGNet beat every frozen encoder on both motor imagery sets (58.04 and 58.02) and on all three evoked responses, and trailed them by wide margins on seizures and slowing. Where a task is well defined and its signal is brief or lateralized, a frozen general encoder read through a compact summary has yet to replace a specialist.

These test sets are small, with two people for BCI-IV-2a, three for Siena and seven for slowing. When we repeated the three tasks so that every participant was tested once, Chiku-L kept its lead on BCI-IV-2a under default readouts (44.73 against 43.06 for UBM base and 40.57 for AXON), and on the overall score PRATIBHA-2 moved into first place (69.61, against 67.72 for Chiku-L). On the larger cohorts we resampled participants 10,000 times. With these default readouts, every interval for Chiku-L against PRATIBHA-2 and UBM base included zero. Against AXON, Chiku-L was ahead by 2.10 points on Sleep-EDF (95\% interval 0.12 to 4.41, uncorrected for multiple comparisons). Supplement~S7 gives all of these results.

\subsection{The same readout for every encoder}\label{sec:lead}
The comparison above leaves an asymmetry, because Chiku kept its scalp sites while the published encoders were averaged. The study itself had shown how much this can matter. We therefore exposed the spatial tokens of AXON, PRATIBHA-2 and UBM base and gave every model the same full readout, the same participants and the same tuning. To avoid reusing the test sets, we worked with the participants outside them and held out groups of people in turn, with five folds per task and seven for BCI-IV-2a. The first comparison uses the original recording and nothing else, which is what an encoder receives in ordinary use.

\plotresult{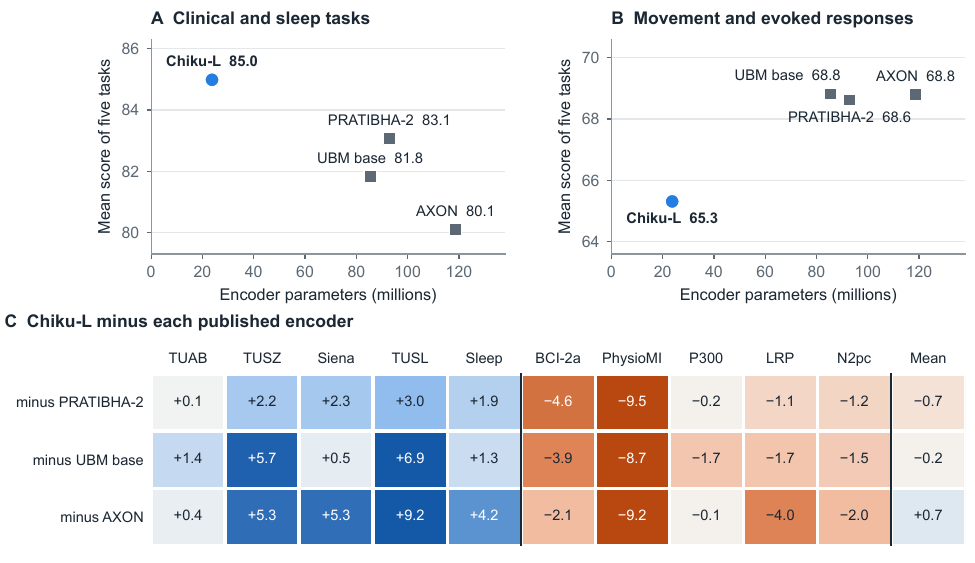}{\textbf{A compact encoder leads on clinical and sleep tasks.} All encoders are frozen, read the original recordings and use the same full readout, folds and tuning, on development participants. A and B, Mean over the five clinical and sleep tasks and over the five movement and evoked-response tasks, against encoder size. The vertical axes span the same number of points. C, Chiku-L minus each published encoder, in points. Blue favors Chiku-L. No signal features are added. Supplement~S11 gives all values.}

Chiku-L had the highest score of the four on all five clinical and sleep tasks (Fig.~\ref{fig:lead}). Averaged over them it reached 84.98, against 83.07 for PRATIBHA-2, 81.84 for UBM base and 80.10 for AXON, which have between 3.6 and 5.0 times as many parameters. On seizures in TUSZ it led by 2.25 to 5.70 points and on sleep staging by 1.30 to 4.24, in at least four of five folds against each rival. On abnormality the margins were narrow, at 0.14 to 1.40 points. Siena and slowing varied widely between folds, and those two leads are less certain. The larger encoders were stronger on the other five tasks, by about 3.4 points on average, and over all ten the four models finished within 1.4 points of one another.

The lead on three of these tasks held in every setting that kept the original recording. We repeated the comparison with the aligned recording as a second view, with the signal features described below, and with both. In every case Chiku-L remained ahead of all three on abnormality, seizures in TUSZ and sleep staging. The lead on slowing did not survive these additions, and the lead on Siena held only without the second view. With the aligned recording alone, which evens out amplitude across the scalp, Chiku-L stayed ahead only on sleep (Supplement~S11). Abnormality and sleep are also the two tasks whose participants UBM had not encountered during pretraining. The pattern agrees with the results of Section~\ref{sec:both}, where band power rewarded an encoder for representing state, which clinical and sleep tasks draw on, and claimed some of the capacity that timing would need.

\subsection{Motor imagery and the limits of a default readout}\label{sec:fair}
The same control had a different outcome for motor imagery. We held out each of the nine participants of BCI-IV-2a in turn and scored seven encoders with the site readout and with the full readout (Table~\ref{tab:fair}).

\begin{table}[htbp]\centering
\caption{\textbf{Motor imagery with the same readout for every encoder.} Balanced accuracy (\%) on BCI-IV-2a with each of nine participants held out in turn. ``Site'' keeps the mean and maximum at each site, reduced to 256 components. ``Full'' keeps eight time bins per site, or every token if there are fewer, and all components. No spectral features are added. The last column counts participants on whom the encoder beat Chiku-L with the full readout. One checkpoint per row. Bold marks the best in each column.}\label{tab:fair}
{\footnotesize\renewcommand{\arraystretch}{1.13}
\begin{tabular*}{.72\linewidth}{@{\extracolsep{\fill}}lrrr@{}}
\toprule\rowcolor{tblHead}
 & Site & Full & Better than Chiku-L\\\midrule
Chiku-L & 44.04 & 53.20 & --\\
Chiku-M & 44.98 & 52.10 & 3 of 9\\
Flat-Wave M & \textbf{48.32} & 53.67 & 3 of 9\\\midrule
AXON & 46.68 & \textbf{57.56} & 4 of 9\\
PRATIBHA-2 & 45.12 & 57.16 & 5 of 9\\
UBM base & 46.45 & 56.37 & 7 of 9\\
CBraMod & 32.97 & 46.24 & 3 of 9\\
\bottomrule\end{tabular*}
}
\end{table}

Under these conditions the lead that Chiku had shown with default readouts disappeared. With the full readout AXON reached 57.56, PRATIBHA-2 57.16, UBM base 56.37 and Chiku-L 53.20. AXON beat Chiku-L on only four of the nine people, so neither of these two has a dependable advantage. UBM base was more consistent and came out ahead for seven of the nine, although it had seen recordings of this dataset during pretraining. Every encoder improved when read fully, by 5 to 13 points. This is the clearest illustration we have of the fourth stage: what looked like a difference between encoders was largely a difference between summaries. It is also the reason we rest the case for Chiku on the comparison with equal readouts.

\subsection{Encoders and signal features are complementary}\label{sec:signal}
A further question is how much any of these encoders adds to what can be computed directly from the signal. We built a baseline with three blocks that mirror the three kinds of information: log band power and covariance for state, 50-ms voltages after alignment for events, and the pattern of covariance between channels in five frequency bands for location. A simple stacker learns how far to trust each block. Every encoder also received both views of the recording (Section~\ref{sec:align}). Table~\ref{tab:equal_terms} and Fig.~\ref{fig:fair} show the result.

\resulttable[\scriptsize]{equal_terms}{\textbf{Ten tasks with two views and signal features.} Cross-validated scores on development participants, with no test participant used. All encoders share the same full readout, recording views, folds and tuning. One checkpoint per encoder. Signal features combine state, event and location blocks computed directly from the EEG. Bold marks the highest value in each column.}

\plotresult{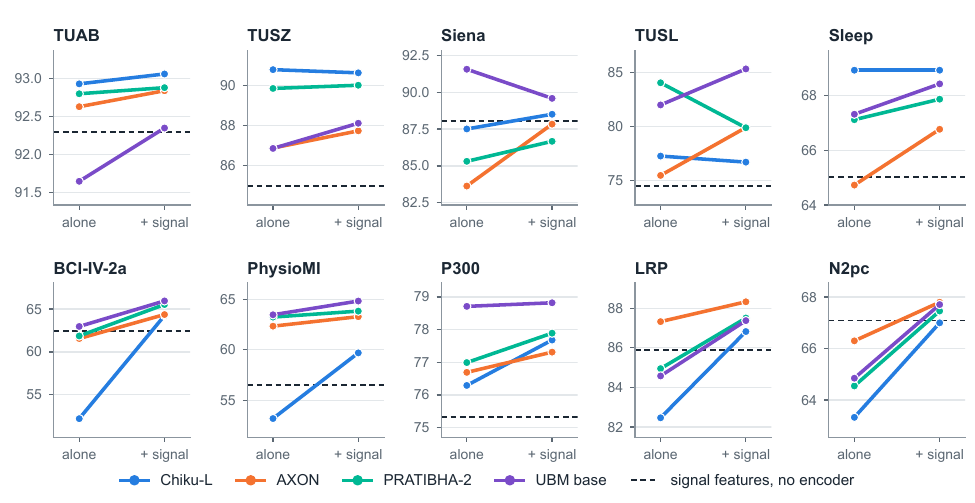}{\textbf{An encoder and simple signal features are stronger together.} Each panel shows one task under the protocol of Table~\ref{tab:equal_terms}. Lines join the score of an encoder alone to its score with signal features added. The dashed line is the signal features with no encoder. Vertical scales differ between tasks.}

The features alone averaged 75.21, within the range of the frozen encoders alone (74.49 to 77.40). They were better than Chiku-L alone on the LRP, the N2pc and both motor imagery sets, slightly better on Siena, and worse on the P300, abnormality, seizures in TUH, slowing and sleep. Adding them to an encoder raised its mean by between 0.9 and 2.8 points, with the largest gain for Chiku-L, and every combination beat the features alone on at least nine of the ten tasks. Pretraining is therefore contributing something that hand-built features lack, chiefly on clinical and sleep tasks, and the features contribute something that a frozen encoder lacks, chiefly timing and lateralization.

With everything combined, UBM base had the highest mean at 78.85, followed by PRATIBHA-2 (77.95), AXON (77.62) and Chiku-L (77.33). UBM base owed its position mainly to slowing, where it led the next encoder by 5.42 points, and to motor imagery. Chiku-L trailed all three on PhysioMI by 3.6 to 5.1 points, in every fold, and exceeded AXON and UBM base on TUSZ by 2.90 and 2.52, again in every fold. The means of the four span 1.52 points, about the same as the gain that each received from the features beside it. For an application, the choice of what to combine with the encoder therefore matters about as much as the choice of encoder, and a compact encoder leaves more room for the combination.

The features and the stacker were developed on these same participants, so the absolute scores are likely to be optimistic. The comparison between encoders is less affected, because all were treated alike.

\subsection{Fine-tuning and the larger Universal Brain Model}\label{sec:adapt}\label{sec:ubm}
A frozen comparison measures what an encoder offers without adaptation. To see what changes when the weights can move, we turned to NeuralBench~\citep{banville2026neuralbench}. There the leading entry is a larger version of the Universal Brain Model, whose weights are not public, with 313 million parameters trained on about 113,000 hours of EEG, MEG, intracranial EEG, fMRI and near-infrared spectroscopy~\citep{banville2026universal}. In the results dated 8 December 2026 it ranks first across all 35 EEG tasks~\citep{neuralbenchscores}. We ran four Chiku models, AXON and PRATIBHA-2 on nine of these tasks and took the scores of UBM and other models from the public release. Scores are normalized against a dummy predictor and averaged over six categories. Because nine tasks are only part of the benchmark, they do not amount to a leaderboard rank.

\resulttable[\scriptsize]{ubm_main}{\textbf{Chiku beside the larger Universal Brain Model on nine NeuralBench tasks.} Balanced accuracy (\%) with the encoder frozen and after fine-tuning, and the category-weighted score. Bold and underline mark the two highest values among the rows shown in each block. UBM is the version with 313 million parameters. Its scores and those of NeuroRVQ come from the public release. $^*$Five tasks (dementia, MMN, N170, LRP and perception) overlap with UBM pretraining. $^\ddagger$The audiovisual test has one participant. Supplement~S10 gives all 16 models.}

UBM is the strongest frozen encoder here (Table~\ref{tab:ubm_main}). Its score of 40.21 is followed by 37.31 for AXON and 35.33 for PRATIBHA-2, with Chiku-L well behind at 23.87. Fine-tuning changes the picture. UBM stays where it was, at 40.24, while Chiku-L gains 10.32 points and Chiku-M 11.36 to reach 34.19 and 35.09. NeuroRVQ~\citep{barmpas2026neurorvq} rises furthest and finishes first with 42.77. The contrast fits the fourth stage: UBM appears to present its information in a form that a frozen probe can use, whereas much of what Chiku offers these tasks becomes accessible once its weights can adapt.

\plotresult{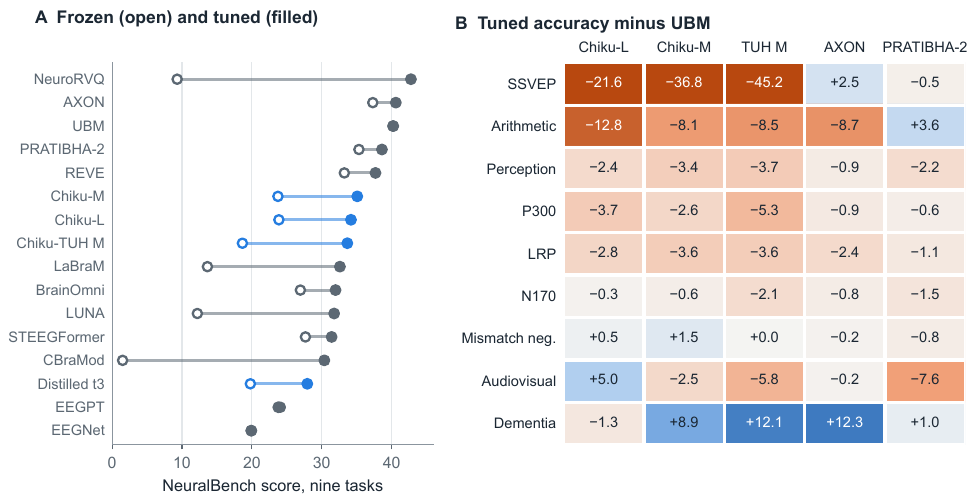}{\textbf{Adaptation on nine NeuralBench tasks.} A, Category-weighted score with the encoder frozen and after fine-tuning. Chiku models are in blue. B, Balanced accuracy after fine-tuning minus that of UBM (313 million parameters), in percentage points. Five tasks overlap with UBM pretraining and one with the multi-site archive (Supplement~S10).}

With about a thirteenth of the parameters of UBM, the tuned Chiku-L finished ahead of it or within 4 points on seven of the nine tasks and had the best audiovisual score of all tuned models, although that test has a single participant. Chiku-M was ahead of UBM on dementia by 8.9 points and on mismatch negativity by 1.6. A single task accounts for 3.14 of the 5.15 points that separate Chiku-M from UBM (Fig.~\ref{fig:neural}). In the SSVEP task the classifier must recognize which of 40 flickering stimuli a person was watching, and the flicker rates differ by a fraction of a hertz. Nine broad band powers cannot tell them apart, so our spectral target gives the encoder no reason to represent the difference. Frozen, Chiku-L reached 19.2\% and UBM 89.3\%. After fine-tuning Chiku-L rose to 73.5\%, still below the 94\% or more of UBM, AXON and PRATIBHA-2. Overlap with pretraining does not explain the advantage of UBM, since on the four tasks without overlap its lead over Chiku-L grows to 10.67 points, driven by SSVEP and mental arithmetic. The first stage, the target, had set this limit before training began.

Fine-tuning also had uneven effects within our own battery. Twenty epochs did little for BCI-IV-2a (52.05, against 53.67 frozen) and a great deal for PhysioMI (55.58, against 39.89).

\subsection{Rare seizures and missing channels}\label{sec:clinic}
Since the strength of Chiku is clinical, we also tested it closer to clinical conditions. Benchmarks usually balance their classes, whereas seizures are rare in practice. In 140.97 hours of continuous Siena recordings, with each of 14 patients held out in turn, only 329 of 50,749 windows contained a seizure. A Chiku-L trained with AdamW reached 45.76\% average precision from its learned features, against 10.26\% for spectral features alone. Pretraining appears to matter most when the event is rare. This was an offline analysis with thresholds chosen in hindsight (Supplement~S9).

Electrodes also fail. When channels were missing at test time, re-estimating the scalp field from those that remained beat filling the gaps with zeros in 39 of 40 comparisons on TUH and in only four of 20 on the three Siena test patients. The field model is a good default for a varied archive and should be checked at each new site.

\section{Designing the next generation}\label{sec:next}
The evaluation leaves a clear picture. A compact encoder can lead where tasks depend on the state of the brain, and it falls behind where they depend on brief or finely tuned signals. Both facts trace back to the target. The remaining question is whether the principles that produced Chiku can also show how to go beyond it.

\subsection{Separate paths for state, event and location}\label{sec:three}
If the three kinds of information compete inside a shared representation, giving each its own path should relieve the competition. We built an encoder on that principle. A shared trunk of factorized attention reads the raw signal and an aligned copy of it. Three branches follow. The event branch predicts the hidden waveform of the aligned signal. The state branch predicts band power of the original signal, where absolute amplitude is meaningful. The location branch predicts how sites covary within hidden seconds. Gradients from the state and location branches are scaled down before they enter the trunk, so that no target can dominate it. The larger version has 12.7 million parameters and drew 1.6 million windows from a new cache of wide-band recordings (0.3--95\,Hz) from 9,813 people.

\plotresult{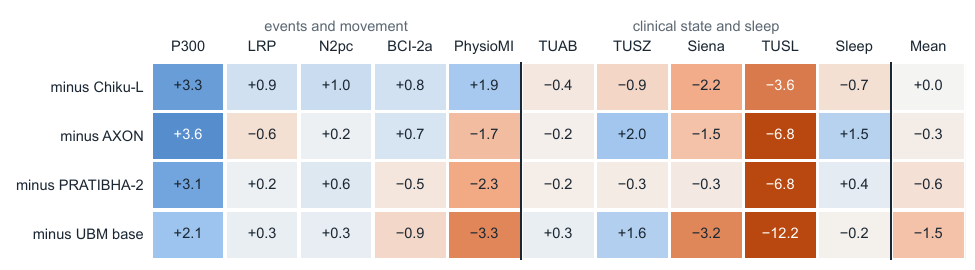}{\textbf{The three-branch encoder against four others.} Difference in cross-validated score on development participants, in points. Every model includes the same signal features. Blue favors the three-branch encoder. Supplement~S11 gives the folds in agreement for each cell.}

The result supports the hypothesis in part (Fig.~\ref{fig:three}). On the P300 the new encoder scored 80.95 with signal features, higher than Chiku-L, AXON, PRATIBHA-2 and UBM base by 3.27, 3.64, 3.06 and 2.13 points and ahead in all five folds against each. Its learned features alone reached 80.96, so the gain came from the encoder. Against Chiku-L it was ahead on all five evoked-response and movement tasks. It was also behind on all five clinical and sleep tasks, by 0.4 to 3.6 points, and the ten-task means were equal (77.35 and 77.33).

Separate branches therefore moved the encoder to a different point on the trade between timing and state, a favorable one for the P300 with about half the parameters of Chiku-L, without abolishing the trade. We see two likely reasons. The new model drew its windows from a cache of 681 hours, while Chiku-L sampled an archive of 5,315, and clinical tasks draw on rare patterns. And the state branch predicts what is visible in a few seconds, while slowing and sleep are defined over longer spans. Because the average did not improve, Chiku remains the model we recommend for general use, and the test sets were not opened for the new one. The experiment is valuable as evidence that a kind of information that Chiku represents weakly can be strengthened by design, at no cost in size.

\subsection{What a successor needs}\label{sec:successor}
Three directions follow from the whole of the evidence. The first is a target with finer resolution in frequency, since nine broad bands are blind to distinctions that some tasks depend on. The second is training data that contains the signals of interest. Clinical archives have few evoked responses and little deliberate movement, and no target can teach what the archive lacks. The third is context longer than ten seconds, which slowing and sleep both call for. None of them depends on a much larger network.

\subsection{Design rules}\label{sec:rules}
Table~\ref{tab:rules} condenses the study into graded rules. \emph{Strong} means that nearly all matched pairs agreed and that the finding held across several sizes, targets or tasks. \emph{Moderate} means consistent evidence from few pairs, one part of the study or one cohort. \emph{Tentative} means that the direction is plausible and needs confirmation in a new setting.

\begin{table}[htbp]\centering
\caption{\textbf{Design rules for an EEG foundation model.} Evidence is graded as described in the text. Points refer to changes in frozen transfer on a 0--100 scale.}\label{tab:rules}
{\scriptsize\setlength{\tabcolsep}{3.5pt}\renewcommand{\arraystretch}{1.16}
\begin{tabularx}{\linewidth}{@{}>{\raggedright\arraybackslash}p{1.55cm}>{\raggedright\arraybackslash}p{4.15cm}>{\raggedright\arraybackslash}X>{\raggedright\arraybackslash}p{3.65cm}>{\raggedright\arraybackslash}p{1.25cm}@{}}
\toprule Choice & Rule & Evidence & When not to apply it & Strength\\\midrule
Target & Predict band power and waveform together for a general encoder. & Keeps state sensitivity and recovers 73\% of evoked-response loss. $+0.78$ over band power alone, 15 of 18 pairs. & If only timing matters, drop band power ($+3.8$ P300, $+4.5$ LRP). If fine frequency matters, neither target suffices. & Strong\\
Branches & Give events a path of their own when timing matters. & P300 $+3.3$ over Chiku-L, 5 of 5 folds, with half the parameters. & Clinical and sleep tasks lost 0.4 to 3.6 points. One seed. & Tentative\\
Error model & Learn the variance of heavy-tailed targets. & $+6.5$ TUAB, $+8.7$ TUSZ, $+7.2$ sleep for a waveform target, 3 of 3 pairs each. & Band-power targets gain little. Never use the variance to discard windows. & Moderate\\
Input & Give the encoder one lightly processed signal. & A raw stream scored higher on 9 of 10 tasks at size S and 8 of 10 at M. & Very small encoders were not tested. & Moderate\\
Mask & Match the mask to the span of the target. & Blocks lost 1.0 point to random patches under waveform MSE, 3 of 3 pairs. & Mask and target were not fully crossed. & Tentative\\
Backbone & Choose it together with the target, and keep sites separate inside it. & The ranking of four families reversed with the pretraining task. & Families were not tuned equally. & Moderate\\\addlinespace[2pt]
Optimizer & Use Muon with width-scaled rates. & $+1.09$ over AdamW, 18 of 18 pairs. & Not tested above 24M parameters. & Strong\\
Size & Fix the schedule first, then grow the model. & S to L gained 0.04 on a short schedule and 0.62 on a long one. & Much larger budgets than ours. & Strong\\
Archive & Collect what the run can visit, and choose sources for the target tasks. & 300 and 5,315 hours were equal at 400,000 draws. Eight times the archive gave $+0.21$. & Runs long enough to visit the extra hours. & Strong for coverage\\
Compression & Distill small encoders. & $+3.04$ over direct training, 25 of 25 pairs. & When no teacher exists, or for slowing below 2.5M parameters. & Strong\\\addlinespace[2pt]
Stopping & Compare finished schedules only. To save compute, shorten the whole schedule. & Loss chose correctly in 6 of 18 pairs midway and 16 of 18 at the end. & Runs that share a schedule can be compared earlier. & Strong\\
Monitoring & Track several frozen tasks beside the loss. & Seizure detection peaked before the loss in 5 of 6 runs. & Changes were small. Six short runs. & Moderate\\\addlinespace[2pt]
Readout & Keep scalp sites. Keep time and small components for brief responses. & Sites: $+2.30$, 145 of 147. Time and detail: up to $+24$ on the LRP. & Abnormality and seizure presence gain nothing from sites. & Strong\\
Alignment & Add a participant-aligned copy. Do not replace the original. & Replacing cost 4 of 5 encoders 1.1 to 6.3 points. Adding helped 4 of 5. & When a person's windows are not available together. & Moderate\\
Baselines & Report raw signal, simple features, an untrained encoder and equal readouts for rivals. & A lead of 4.9 points disappeared with equal readouts. Simple features matched frozen encoders. & Always applies. & Strong\\
Label-free score & Use EEG-ness to shortlist for sleep and slowing. & $\rho=0.89$ and $0.78$, and it held in unseen series. & Evoked responses ($\rho=-0.04$) and optimizer choice. & Strong within scope\\
\bottomrule\end{tabularx}}
\end{table}

Taken together, the rules suggest that design should proceed backward from the application. The first step is to decide which of state, event and location each task requires, and to define a readout that preserves them, verified on raw voltage. Targets can then be chosen to reward all of the information that the readout can carry, including fine frequency where it matters. With the number of draws fixed, an archive of matching size can be assembled from sources that contain the signals of interest, and a small encoder trained to the end of its schedule before a larger one is considered. The more common order runs from scale to application, where a loss at one step can remain hidden until the last.

\section{Discussion}
\subsection{Why a small encoder can lead}
The evidence favors a view of pretraining as allocation. A finite encoder, trained for a finite time, spends its capacity on what the loss rewards. Band power, waveform and learned variance each redirected that spending, and nearly every gain on one group of tasks was accompanied by a loss on another. Choices that made learning more efficient, such as the optimizer, the length of training and a teacher, raised most tasks together. Chiku does well for its size because its capacity is spent on information that clinical and sleep tasks use, and because its readout delivers that information intact. It falls behind on movement and evoked responses for the same reason, since band power claims part of the capacity that timing would need.

This view also explains why published encoders of very different sizes finish so close together. On most tasks a frozen encoder, ours or a published one, performed about as well as a careful set of features computed from the signal. The two were complementary almost everywhere, and the advantage of pretraining was clearest on seizures, slowing and sleep, where the relevant patterns are subtle. That is where the clinical need is greatest, and it is where a model small enough to run beside the patient would be most useful.

\subsection{What this means for future models}
Scale will continue to help EEG foundation models, and our results give no reason to avoid it. They suggest that it should come later. In our experiments a longer schedule, a suitable optimizer and a readout that keeps location each returned more than a ninefold increase in parameters, and each can be settled on small encoders before a large run begins. A teacher then allows what a large model has learned to be carried in a small one. We expect the most useful encoders of the coming years to be designed in this order, with the information that an application needs defined first and the size of the network last.

\subsection{Limits}\label{sec:limits}
\paragraph{Selection.} We used the same ten test tasks to choose among the configurations of the controlled study and to describe them. The ranking of 87 configurations is exploratory, and many configurations share models or participants. The comparisons with equal readouts used development participants, including for the design of the signal features. The one exception is Table~\ref{tab:fair}, which rotates through all nine people of BCI-IV-2a and informed no choice.
\paragraph{Uncertainty.} Several test sets contain only a handful of people. Each encoder contributes one checkpoint to the comparisons with equal readouts, and each published encoder one checkpoint throughout. Several of the leads we report are small. Several rows of Fig.~\ref{fig:atlas} rest on three pairs.
\paragraph{Confounding.} The two training schedules differ in length and in learning-rate decay. The archives differ in montage, artifacts and patient mix as well as size. Published encoders differ from ours in data, objective and architecture together, so differences between them and Chiku cannot be assigned to one cause. In particular, the clinical share of its pretraining archive may contribute to the lead of Chiku on clinical tasks.
\paragraph{Scope.} Our budgets reach 1.6 million windows and 24 million encoder parameters for the main comparisons. Effects of scale beyond that range are outside the study.
\paragraph{Data.} We excluded known TUH evaluation participants and removed duplicate files, but could not match individuals across all archives or audit the training data of every published encoder. In the comparisons on development participants, training participants of the TUH tasks may appear without labels in the pretraining data of any TUH-trained model, including ours. The overlap is widest for UBM, whose released configuration lists Siena, PhysioMI, BCI-IV-2a and five ERP CORE paradigms, including the LRP, among its pretraining sources, and the P300 and N2pc recordings come from the same people. It also uses the TUH corpus after removing the participants of TUAB, so those of TUSZ and TUSL may be included. Of our ten tasks only TUAB and Sleep-EDF are clear of it. No labels were used, but familiarity with the recordings may favor UBM base on the rest. In the TUH seizure task, seizure and background windows come from different recordings, which could help a classifier.

\section{Conclusion}
What an EEG foundation model can do is decided at four stages, and each of them can be designed. The target chooses among state, event and location. The budget has to be long enough for the model and its archive, candidates are best compared once training has finished, and the readout has to pass on what was learned. Chiku is what follows from addressing the four in turn. With about a quarter of the parameters of the strongest published encoders it led them on abnormality, seizures in the larger cohort and sleep staging, and with 122,448 parameters it kept most of its overall performance. A further encoder built on the same principles had the best P300 score in our comparison. The study was as useful where it corrected us, since an apparent lead in motor imagery proved to come from the readout.

EEG has advantages that few other fields enjoy. Its signals have been studied for a century, and we know a good deal about which of their properties carry meaning. The most promising path is to use that knowledge directly, by deciding which information must survive and then designing every stage to preserve it. Models built in this way can be small, and they can be ready for the places where EEG is recorded.

\section*{Code and data availability}
The code, aggregate results and scripts that reproduce the tables and figures are available at \url{https://github.com/jeetblahiri/chiku}. Institutional agreements restrict redistribution of recordings from IHBAS, Max Healthcare and Medicade. All other datasets are publicly available from their original providers under their respective access terms.

\small\linespread{1.015}\selectfont
\setlength{\bibsep}{4pt}
\bibliographystyle{unsrtnat}
\bibliography{refs}
\end{document}